\documentclass[letterpaper]{article} 
\usepackage{aaai2027} 
\usepackage[hyphens]{url}  
\usepackage{graphicx} 
\usepackage{natbib}  
\usepackage{caption} 
\usepackage{algorithm}
\usepackage{algpseudocode}

\usepackage{newfloat}
\usepackage{listings}
\DeclareCaptionStyle{ruled}{labelfont=normalfont,labelsep=colon,strut=off} 
\floatstyle{ruled}
\newfloat{listing}{tb}{lst}{}
\floatname{listing}{Listing}

\usepackage{booktabs}
\usepackage{makecell}

\usepackage{enumitem}
\usepackage{xspace}
\usepackage{amsmath}
\usepackage{xcolor}
\usepackage{float}
\usepackage{booktabs}
\usepackage{multirow}
\usepackage{siunitx}
\usepackage{amssymb}
\usepackage[table]{xcolor}
\usepackage{algorithm}
\usepackage{algpseudocode}
\usepackage{amsmath}
\usepackage{tabularx}
\usepackage[most]{tcolorbox}
\usepackage{pifont}
\definecolor{deepred}{RGB}{110,0,20}
\definecolor{deepgreen}{RGB}{0,85,60}

\usepackage{pgfmath}

\title{\textsc{MedDoX}: Multi-Agent Experience Learning for \\Document-Grounded Clinical Reasoning}
\author{
    Siqing Li$^{1,2}$\thanks{These authors contributed equally to this work.},
    Luming Yang$^{2}$\footnotemark[1],
    Yixia Li$^{1}$,
    Hong-Yu Zhou$^{3}$,
    Guanhua Chen$^{1}$\thanks{Corresponding author.}
}
\affiliations{
    $^1$Southern University of Science and Technology\\
    $^2$The Ohio State University\\
    $^3$Tsinghua University \\
}

\begin{document}

\maketitle

\begin{abstract}
Although large language models (LLMs) achieve impressive performance on medical question answering, real-world clinical reasoning requires integrating external documents, yet fine-tuning and snippet-based retrieval methods fail to provide sufficient contextual information. We propose \textsc{MedDoX}, an agentic framework that transforms medical documents into an expandable repository of reasoning experience. Inspired by human medical learning, we view a multi-agent system as a self-evolving experience synthesis engine, to simulate progressive learning from target documents. The resulting structured experiences are evidence-grounded and directly reusable as in-context learning exemplars, enabling plug-and-play adaptation of any foundation model without parameter updates. Experimental results on rare-disease clinical guideline benchmark show consistent improvements across both open-source and commercial models: Qwen3.5-9B achieves a 10.43 \textit{pp} Top-1 accuracy absolute gain on the subset of RareArena, surpassing GPT-4o by 9.01 \textit{pp}, while GPT-4o further improved by +16.2\% and GPT-5.2 by +7.4\% relatively. \textsc{MedDoX} also demonstrated its performance on CMExam and MedQA in evidence-based experiments. These results show that experience learning offers a scalable mechanism for integrating evolving knowledge into LLMs for reliable reasoning. 
\end{abstract}

\begin{figure*}[!t]
    \centering
    \includegraphics[width=1\linewidth]{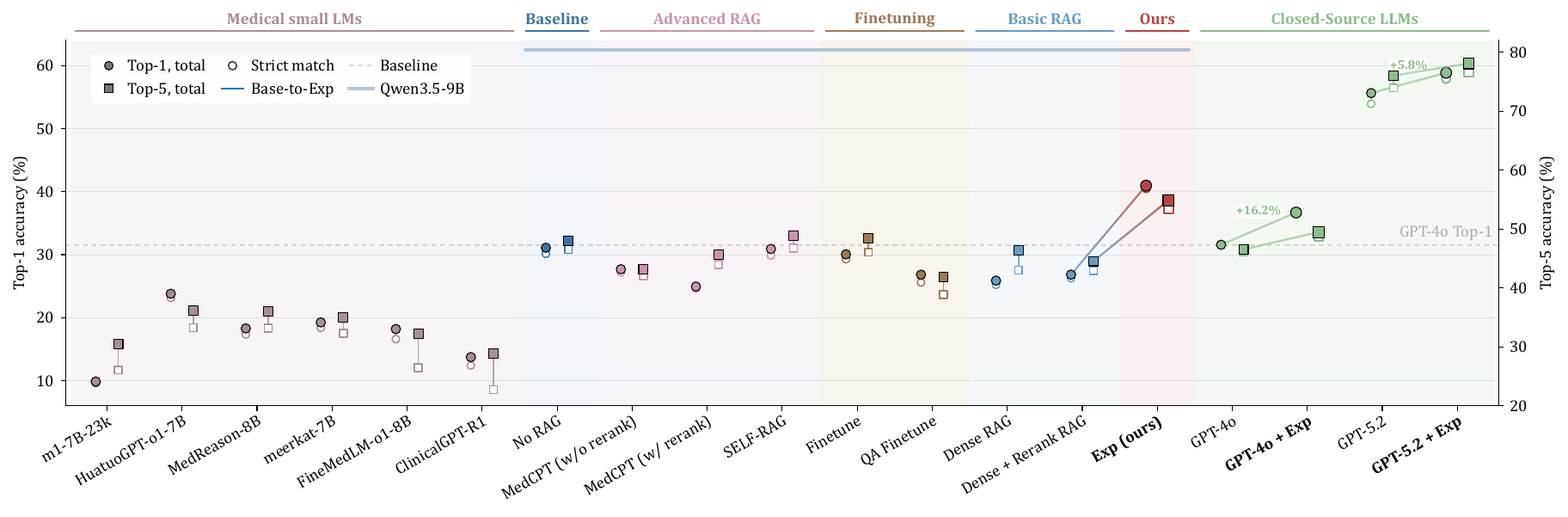}
    \caption{\textbf{Full performance results of different models and ours on the RareArena rare diseases subset benchmark.} Different colors represent models belonging to different category groups. The left-hand axis displays the Top-1 results, while the right-hand axis displays the Top-5 results. Filled markers denote total scores, while open markers denote strict-match scores.}
    \label{fig:fullteaser}
\end{figure*}

\section{Introduction}
In recent years, large language models (LLMs) trained on massive and diverse corpora have demonstrated emerging competence in medical question answering and clinical reasoning \cite{sun-etal-2025-reasonmed,chen2024huatuogpt}. However, real-world clinical practice depends not only on parametric knowledge but also on consulting knowledge-dense documents such as textbooks, clinical guidelines and research papers. These sources are frequently updated and cannot be fully anticipated during pretraining.
Existing approaches only partially address this problem. Supervised fine-tuning (SFT) adapts models to medical tasks \cite{kim2025small}, but it relies on costly data annotation from documents and suffers from the static nature of parametric knowledge. Retrieval-augmented generation (RAG) improves factual grounding by injecting external evidence at inference time, but it typically struggles to support multi-step clinical reasoning that requires evidence across documents \cite{chen2026rethinking}. 

Recent advances in agentic LLM systems suggest experiential memory as an alternative paradigm, which stores past trajectories and abstracted strategies for future reuse, enabling self-improvement through exemplar replay or in-context imitation \cite{silver2025welcome,hu2025memory}. However, existing memory frameworks are typically agent-centric and tightly coupled with specific architectures, limiting their portability and reuse \cite{zhang2025agentic,cai2025flexcontinuousagentevolution,liu2026skillsvote}. This gap motivates a key research question: can agentic interaction be used to externalize experience from medical documents into structured, model-agnostic resources for clinical reasoning? Such a view is also consistent with human medical education, where competence is developed through iterative reading, note-taking, and practice, gradually internalizing experience rather than merely accumulating isolated facts.

In this paper, we propose \textsc{MedDoX} (\textbf{Med}ical \textbf{Doc}ument E\textbf{X}perience) to enhance document-grounded clinical reasoning. Rather than retrieving external documents as static evidence, \textsc{MedDoX} proactively transforms them into structured reasoning experiences that are reusable across models. Through in-context learning (ICL) \cite{brown2020language}, the externalized experiences can be used as structured exemplars to induce document-grounded clinical competence without parameter updates. Human medical education provides a natural analogy that learning proceeds through iterative reading and note-taking, gradually internalizing experience rather than accumulating isolated facts.

From a memory-centric perspective, we view a multi-agent system (MAS) as a naturally self-evolving experience synthesis engine. To realize this idea in medicine, we place the target document collection into a structured document forest that provides a domain-specific and explorable knowledge environment. Within this environment, the MAS performs automatic experience accumulation through a question–answer (QA)-driven interaction process: \textit{planner} navigates document segments; \textit{examiner} formulates grounded questions; \textit{student} produces evidence-supported reasoning; \textit{judge} delivers multi-dimensional feedback, and \textit{reflector} summarizes errors and excellent examples. With repeated exploration and reflection, the system autonomously synthesizes high-quality, layered experiences that resemble the progression of medical training, from foundational knowledge consolidation to complex multi-step clinical reasoning. All synthesized instances are organized into an external experience repository. Through ICL, this repository can be plugged into different LLMs as structured exemplars, enabling adaptation to evolving medical knowledge without parameter updates.

Empirically, we evaluate \textsc{MedDoX} on RareArena \cite{chen2026rarearena}. As shown in Figure \ref{fig:fullteaser}, using an experience repository built from rare-disease clinical guidelines, Qwen3.5-9B achieves a 10.43 percentage points (\textit{pp}) Top-1 accuracy gain, surpassing GPT-4o (+9.01 \textit{pp}). Commercial models also benefit, including GPT-4o (+5.12 \textit{pp}) and GPT-5.2 (+3.98 \textit{pp}), demonstrating the transferability of the externalized experience. Beyond rare-disease reasoning, we further conduct evidence-based experiments on CMExam \cite{liu2023benchmarking} and MedQA \cite{jin2021disease} using eight authoritative medical textbooks, which similarly support the effectiveness of the external experience repository.\footnote{Our code is publicly available at \url{https://github.com/sustech-nlp/MedDoX}.}

\section{Related Work}
\subsection{Document-based Medical Reasoning}

\noindent\textbf{1) Parameterized Knowledge Injection.} This line of research synthesizes training data from domain-specific documents and then applies SFT to internalize document-level knowledge into model parameters. Specifically, PMC-LLaMA \cite{wu2024pmc} and MMed-IFT \cite{zhou2024democratizingmultilinguallargelanguage} automatically construct QA pairs to inject general medical knowledge and task-specific specialization; Meerkat \cite{kim2025small} uses medical textbooks as seeds and a teacher model to generate training data, allowing smaller models to acquire medical reasoning capabilities. 

\noindent\textbf{2) RAG.}
To alleviate knowledge staleness and hallucinations, existing studies adopt RAG to retrieve external medical documents during inference. MedCPT \cite{jin2023medcpt} trains a domain-specific dual-encoder on PubMed query–document pairs. Subsequent research mainly focuses on query optimization to retrieve more relevant information. For example, Med-R\textsuperscript{2} \cite{keer2026med} and RGAR \cite{liang2025rgar} iteratively refine medical queries based on generation feedback, while SeRTS \cite{hu-etal-2024-serts} incorporates Monte Carlo Tree Search with relevance feedback. For complex reasoning, RAG\textsuperscript{2} \cite{sohn-etal-2025-rationale} enhances queries with rationales, and Self-RAG \cite{asai2024self} introduces self-reflection and re-ranking to filter retrieved evidence.

\subsection{Experience Learning and Multi-Agent}
Experience learning has emerged as a promising direction, where data is derived from agentic environment interactions rather than text \cite{silver2025welcome}. Agents retrieve reflective summaries or compact experience units to enable continual self-improvement without retraining. For example, Reflexion \cite{shinn2023reflexion}, A-MEM \cite{xu2026mem}, and Memento \cite{zhou2508memento} store structured reflections in episodic memory. ExpeL \cite{zhao2024expel} and ExpRAG \cite{ferraz2026retrieval} explore experience extraction and retrieval to enhance reasoning and generalization.

Multi-agent collaboration further strengthens experience learning. This paradigm is particularly suitable for medical reasoning, where rigor and cross-specialty expertise are critical. MedAgents \cite{tang2024medagents} and MedAide \cite{yang2025medaide} establish the foundation for multi-agent collaborative medical reasoning through multi-round discussions and decision-making. Currently, experiential learning in medical agents typically involves externalizing interaction logs and reasoning trajectories, thereby enhancing subsequent collaborative strategies~\cite{hu2025landscape}. For example, RareAgents~\cite{chen2026rareagents} combines rare disease knowledge, cross-specialty collaboration, and memory mechanisms to facilitate experience reuse; Agent Hospital~\cite{li2024agent} enables doctor agents to accumulate diagnostic experience through virtual clinical interactions.

\section{Methodology}
We propose \textsc{MedDoX}, a document-grounded experience learning framework that transforms authoritative medical documents into evidence-grounded and reusable reasoning experiences. Given a set of unlearned documents, \textsc{MedDoX} distills specialized medical knowledge into experience units that can be retrieved and incorporated by LLMs via ICL. To achieve this, we design a MAS that iteratively collaborates over a document-forest environment, synthesizing layered reasoning experiences from knowledge construction stage to clinical integration stage, corresponding to progressive levels of medical cognitive development.

Formally, the experience repository is defined as:
$\mathcal{E} = \{ e_i \}_{i=1}^{N}$. Each experience is represented as: $e_i = (q_i, a_i, r_i, C_i, m_i, k_i)$, where \(q_i\) is a generated question or clinical case, \(a_i\) is the evidence-grounded answer, \(r_i\) is the traceable reasoning trajectory, \(C_i\) is the set of supporting evidence snippets from the document, \(m_i\) is the distilled reflection, and \(k_i\) is associated keywords of this experience unit. During model inference, relevant experiences are retrieved to provide in-context demonstrations, enabling the target model to behave as if it has learned from the original medical documents.

\begin{figure*}
    \centering
    \includegraphics[width=1\linewidth]{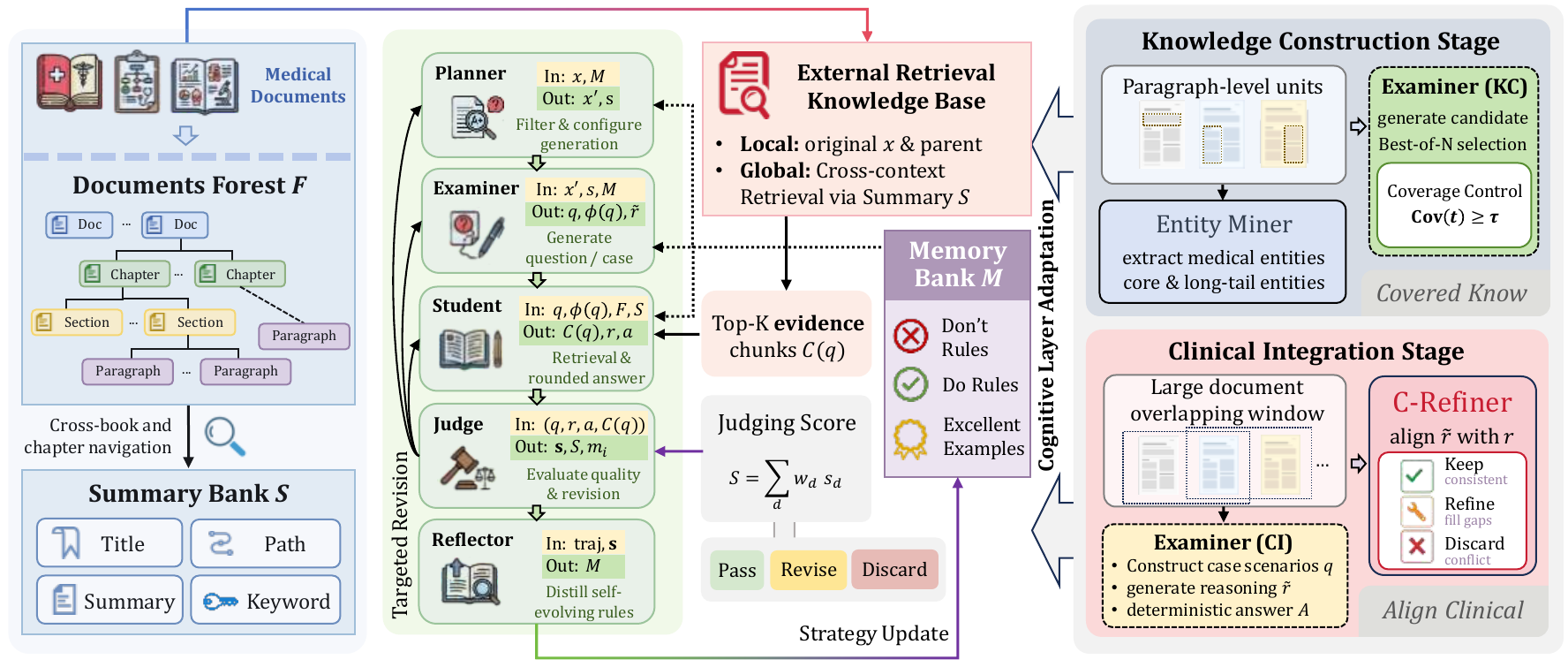}
    \caption{\textbf{Cognitively layered experience synthesis of \textsc{MedDoX}.} Medical documents are organized into a structured document forest with a summary bank as the interaction environment (left). A multi-agent system iteratively generates and refines evidence-grounded reasoning experiences (middle). Cognitive stages are modeled: entity-aware knowledge construction and clinical integration with consistency refinement (right).}
    \label{fig:MAS}
\end{figure*}

\subsection{Structured Medical Document Forest}
\label{doc}

Medical documents typically exhibit explicit hierarchical organization, serving as navigation for learners. To preserve such hierarchical semantics and construct a traceable environment, we transform the medical documents into a structured forest \(F\): $F = \{T_1, T_2, \dots, T_M\}$. The unlearned documents are integrated into \(F\) with the same preprocessing. To support cross-book and chapter retrieval and global navigation, we further construct a summary memory bank \(S\) for coarse-grained localization of relevant sections in agent retrieval.

\subsection{Multi-Agent Experience Synthesis}
\label{multi}
Based on the structured environment, \textsc{MedDoX} formulates experience construction as an interactive learning process over unlearned medical documents. Rather than directly generating experience from isolated text chunks, we employ multiple specialized agents to iteratively read, question, retrieve, answer, evaluate, revise, and reflect. For each document unit \(x\) sampled from unlearned documents, the system executes a unified learning loop: $x \rightarrow q \rightarrow C \rightarrow (r,a) \rightarrow (s,m)$, where \(q\) is a generated question or clinical case, \(C\) is the retrieved evidence set, \(r\) and \(a\) are the evidence-grounded reasoning trajectory and final answer, \(s\) is the quality assessment result, and \(m\) is the distilled reflection. Notably, although the experience synthesis process follows a unified pipeline, it is adaptively tailored to different stages of medical cognitive development.

In order to better organize these agents, we designed a decentralized collaborative system based on the blackboard architecture. Each agent is conditionally activated through dynamic read–write operations on the shared blackboard state, thereby enabling asynchronous iterative optimization and cross-role collaboration. The loop is implemented by five core agents, as illustrated in Figure \ref{fig:MAS}. The respective roles are defined as follows. The codebase provides prompts, settings, and hyperparameters.

\paragraph{1) Planner.} Given a document unit \(x\), the Planner first determines whether it contains learnable medical information. Non-informative units, such as prefaces or purely transitional text, are excluded from experience construction. During the knowledge construction stage, Planner focuses on whether \(x\) contains explicit medical knowledge (e.g., concepts, mechanisms, or treatments) and accordingly assigns the question type and difficulty level to guide subsequent generation. During the clinical integration stage, Planner examines whether \(x\) provides sufficient contextual evidence to support case-based clinical-reasoning. 

\paragraph{2) Examiner.} 
Based on the document unit $x$ selected by the Planner, the Examiner formulates a question \(q\) to initiate experience synthesis and provides a set of keywords \(k_i\) associated with the question. During the knowledge construction stage, guided by the Planner-specified strategy, it selects core and long-tail medical entities to generate targeted questions, ensuring dense foundational knowledge exposure. In contrast, during the clinical integration stage, the Examiner constructs case-based scenarios that simulate authentic clinical encounters, integrating chief complaints, examination findings, \textit{etc.} to support a deterministic decision. To support reflective alignment, it also generates an initial reasoning trajectory \(\tilde{r}\) based on internal medical priors, which is compared with document-grounded reasoning for verification.

\paragraph{3) Student.} 
The Student simulates an open-book medical learner who must answer a question \(q\) by grounding its reasoning in retrieved evidence rather than relying solely on parametric memory. The external retrieval knowledge base consists of three sources: the original paragraph \(x\), its parent chapter, and additional sections identified through summary-level retrieval.

\paragraph{4) Judge.}
The Judge serves as a structured quality controller to ensure the reliability and medical rigor of synthesized experience. Given the tuple \((q, a, r, \mathcal{C}(q))\), it evaluates each sample along three dimensions: retrieval relevance, medical correctness, and reasoning completeness, further generating a brief reflective comment \(m_i\). Formally, the Judge produces a score vector \(\mathbf{s} = (s_{\mathrm{rel}}, s_{\mathrm{med}}, s_{\mathrm{rea}})\), where \(s_{\mathrm{rel}}\) measures the alignment between retrieved evidence and the question, \(s_{\mathrm{med}}\) verifies the factual correctness of the answer, and \(s_{\mathrm{rea}}\) assesses whether the reasoning process is coherent.

\paragraph{5) Reflector.}
Beyond instance-level quality control, \textsc{MedDoX} incorporates a Reflector to accumulate reusable learning strategies across samples. The Reflector records the full generation trajectories in batches. For failed samples, it identifies recurring error patterns and abstracts them into reusable \textit{Don't} rules. For high-quality samples, it distills effective reasoning and generation strategies into \textit{Do} rules, while retaining representative high-scoring cases as exemplars.
All reflections are stored in a memory bank \(M\). During subsequent experience generation, relevant entries are retrieved based on the current generation state and injected into the prompts of other agents. Through this iterative mechanism, our MAS progressively reduces recurrent errors and promotes the reuse of validated reasoning patterns.

\subsection{Cognitively Layered Experiences}
\label{layered}

Medical expertise develops progressively from structured knowledge acquisition to integrated clinical reasoning. Accordingly, we model experience generation as a cognitively progressive process within a unified pipeline, with stage-specific adaptations aligned to different learning phases.

\paragraph{Knowledge Construction Stage.}
The theoretical knowledge internalization stage focuses on foundational medical knowledge using paragraph-level units to ensure fine-grained coverage. To prevent overemphasis on salient concepts, an Entity Miner extracts medical entities (e.g., diseases, symptoms, or examinations), and categorizes them into core and long-tail entities. For a paragraph \(x\), let \(\mathcal{Z}_x\) denote its entity set and \(\mathcal{Z}_{\mathrm{cov}}\) the entities already covered by accepted questions; the coverage ratio is defined as \(\operatorname{Cov}(x)=\frac{|\mathcal{Z}_{\mathrm{cov}} \cap \mathcal{Z}_x|}{|\mathcal{Z}_x|}\). During the Examiner stage, core entities are sampled with replacement and long-tail ones without to generate multiple candidate questions, reinforcing central concepts and covering rare knowledge. The system adopts a Best-of-\(N\) strategy to select questions by maximizing entity coverage and minimizing redundancy with previously accepted questions. Experience synthesis based on the current document unit terminates once the coverage ratio exceeds a threshold.

\paragraph{Clinical Integration Stage.}
The clinical integration stage models the transition to deep medical reasoning by using larger overlapping document windows to preserve contextual coherence, simulating the learner’s gradual engagement in practice-oriented inference. The Examiner constructs document-grounded case scenarios and provides an internally generated reasoning trajectory with a deterministic answer. To emulate reflective validation in clinical practice, a Consistency Refiner reconciles the internally generated reasoning path \(\tilde{r}\) with the evidence-grounded reasoning path \(r\) generated by Student. If the conclusions are aligned, the evidence-grounded \(r\) is retained; if intermediate reasoning steps contain gaps, the refiner completes the chain under the principle of evidence priority; if conflicts arise in the core diagnosis or essential treatment principles, the sample is discarded. This progressive framework models the developmental pathway from knowledge assimilation to clinical integration while ensuring explicit evidence alignment and reasoning traceability.

\subsection{Experience Retrieval for Inference}
\label{downstream}
At inference time, we design a lightweight yet effective hybrid retrieval method to enable efficient utilization of the synthesized experience repository. The experiences are treated as a general external memory that can be flexibly incorporated into arbitrary LLMs via ICL. Each experience \(e_i = (q_i, a_i, r_i, C_i, m_i, k_i)\) is indexed by QA and keywords.

Given a new clinical query \(q^\ast\), we retrieve relevant experiences through three complementary signals. 
First, we apply BM25 \cite{robertson2009probabilistic} to perform lexical matching between \(q^\ast\) and the concatenated QA text \((q_i, a_i)\), ensuring accurate recall of critical medical entities. Second, we compute dense semantic similarity using the pretrained embedding model BGE-M3 \cite{chen-etal-2024-m3}, $\operatorname{Dense}(q^\ast, e_i) = \operatorname{sim}\bigl(\mathbf{h}_{q^\ast}, \mathbf{h}_{(q_i,a_i)}\bigr)$, where \(\mathbf{h}_{q^\ast}\) and \(\mathbf{h}_{(q_i,a_i)}\) denote dense representations capturing global semantic associations. To better align retrieval with clinical diagnostic reasoning, each keyword set \(k_i\) is expanded using phenotype- and diagnosis-related relations in PrimeKG \cite{chandak2023building} and compute a keyword-level score $\operatorname{Dense_KW}(q^\ast, e_i) = \operatorname{sim}\bigl(\mathbf{h}_{q^\ast}, \mathbf{h}_{k_i^{\text{exp}}}\bigr)$, where \(k_i^{\text{exp}}\) denotes the graph-augmented keywords. This structured signal complements both lexical and global semantic matching.
The final retrieval score is obtained via weighted fusion:
\begin{multline*}
\operatorname{Score}(q^\ast, e_i)
= \alpha\,\operatorname{Dense}(q^\ast, e_i) \\
+ \beta\,\operatorname{BM25}(q^\ast, e_i)
+ \sigma\,\operatorname{Dense_KW}(q^\ast, e_i),
\end{multline*}
where \(\alpha, \beta,\sigma\) are tunable hyperparameters. We select the top-\(k\) candidates and further re-rank them using the cross-encoder bge-reranker-v2-m3 \cite{chen-etal-2024-m3}, which models fine-grained token-level interactions.

The highest-ranked experiences are formatted as in-context demonstrations. This modular design enables document-grounded medical competence to be flexibly integrated into foundation models while remaining reusable and continuously expandable as medical knowledge evolves.

\begin{table*}[t]
\centering
\scriptsize
\setlength{\tabcolsep}{5pt}
\renewcommand{\arraystretch}{0.75}
\begin{tabular}{llcc
S S S S S S S}
\toprule
\textbf{Category} & \textbf{Model} 
& \textbf{Exp} 
& \textbf{Base Model} 
& \textbf{Top1 S} 
& \textbf{Top5 S} 
& \textbf{Top1 T} 
& \textbf{Top5 T} 
& \textbf{Top1 Err} 
& \textbf{Top5 Err}
& \textbf{Rel. Imp.} \\
\midrule

Baseline Internal
& \textit{w/o} RAG (Qwen3.5-9B)
&
& $\checkmark$
& \cellcolor{yellow!20}30.1
& \cellcolor{yellow!20}46.5
& \cellcolor{yellow!20}31.1
& \cellcolor{yellow!20}48.0
& \cellcolor{yellow!20}68.9
& \cellcolor{yellow!20}52.0
& \cellcolor{yellow!20}0.0 \\
\midrule
\multirow{5}{*}{Medical Fine-tuned SLMs}
& HuatuoGPT-o1-7B
&
&
& 23.1
& 33.3
& 23.8
& 36.2
& 76.2
& 63.8
& -23.5 \\
& MedReason-8B
&
&
& 17.4
& 33.2
& 18.3
& 36.0
& 81.7
& 64.0
& -41.2 \\
& Meerkat-7B
&
&
& 18.4
& 32.3
& 19.2
& 35.0
& 80.8
& 65.0
& -38.3 \\
& FineMedLM-o1
&
&
& 16.6
& 26.5
& 18.2
& 32.2
& 81.8
& 67.8
& -41.5 \\
& ClinicalGPT-R1
&
&
& 12.4
& 22.8
& 13.7
& 28.9
& 86.3
& 71.1
& -55.9 \\

\midrule
\multirow{2}{*}{Doc Fine-tune}
& Doc Fine-tune
&
& $\checkmark$
& \cellcolor{red!22}29.3
& \cellcolor{red!17}46.1
& \cellcolor{red!23}30.0
& \cellcolor{green!16}48.4
& \cellcolor{red!23}70.0
& \cellcolor{green!16}51.6
& \cellcolor{red!23}-3.5 \\
& Doc QA Fine-tune
&
& $\checkmark$
& \cellcolor{red!52}25.6
& \cellcolor{red!60}38.9
& \cellcolor{red!46}26.8
& \cellcolor{red!60}41.9
& \cellcolor{red!46}73.2
& \cellcolor{red!60}58.1
& \cellcolor{red!46}-13.8 \\

\midrule
\multirow{2}{*}{Original Doc RAG}
& Doc Dense RAG
&
& $\checkmark$
& \cellcolor{red!55}25.2
& \cellcolor{red!36}43.0
& \cellcolor{red!53}25.9
& \cellcolor{red!27}46.4
& \cellcolor{red!53}74.1
& \cellcolor{red!28}53.7
& \cellcolor{red!53}-16.7 \\
& Doc Dense + Rerank
&
& $\checkmark$
& \cellcolor{red!46}26.3
& \cellcolor{red!36}42.9
& \cellcolor{red!46}26.8
& \cellcolor{red!40}44.6
& \cellcolor{red!46}73.2
& \cellcolor{red!41}55.5
& \cellcolor{red!46}-13.8 \\

\midrule
\multirow{3}{*}{Enhanced RAG}
& MedCPT (\textit{w/o} rerank)
&
& $\checkmark$
& \cellcolor{red!39}27.2
& \cellcolor{red!41}42.1
& \cellcolor{red!40}27.7
& \cellcolor{red!51}43.1
& \cellcolor{red!40}72.3
& \cellcolor{red!51}56.9
& \cellcolor{red!40}-10.9 \\
& MedCPT (\textit{w/} rerank)
&
& $\checkmark$
& \cellcolor{red!60}24.6
& \cellcolor{red!30}44.0
& \cellcolor{red!60}24.9
& \cellcolor{red!32}45.7
& \cellcolor{red!60}75.1
& \cellcolor{red!32}54.3
& \cellcolor{red!60}-19.9 \\
& SELF-RAG 
&
& $\checkmark$
& \cellcolor{red!17}29.9
& \cellcolor{green!15}46.7
& \cellcolor{red!16}30.9
& \cellcolor{green!16}48.9
& \cellcolor{red!16}69.1
& \cellcolor{green!16}51.1
& \cellcolor{red!16}-0.6 \\

\midrule
\multirow{2}{*}{Agentic RAG}
& Search-R1
&
& $\checkmark$
& \cellcolor{red!41}27.0
& \cellcolor{red!23}45.2
& \cellcolor{red!42}27.4
& \cellcolor{red!17}46.8
& \cellcolor{red!42}72.6
& \cellcolor{red!17}53.2
& \cellcolor{red!42}-11.9 \\
& Search-o1
&
& $\checkmark$
& \cellcolor{red!16}29.9
& \cellcolor{red!19}45.9
& \cellcolor{red!16}30.6
& \cellcolor{red!11}47.6
& \cellcolor{red!16}69.4
& \cellcolor{red!11}52.4
& \cellcolor{red!16}-1.6 \\

\midrule
Experience (Ours)
& Doc Experience (Ours)
& $\checkmark$
& $\checkmark$
& \cellcolor{green!32}40.6
& \cellcolor{green!25}53.4
& \cellcolor{green!31}41.0
& \cellcolor{green!25}54.9
& \cellcolor{green!31}59.1
& \cellcolor{green!25}45.1
& \cellcolor{green!31}31.8 \\
\midrule
\multirow{4}{*}{Closed-source LLMs}
& GPT-4o
&
&
& \cellcolor{green!17}31.6
& \cellcolor{red!17}46.2
& \cellcolor{green!16}31.6
& \cellcolor{red!26}46.5
& \cellcolor{green!16}68.4
& \cellcolor{red!26}53.5
& \cellcolor{yellow!20}0.0 \\
& GPT-4o + Exp
& $\checkmark$
&
& \cellcolor{green!26}36.7
& \cellcolor{green!18}48.8
& \cellcolor{green!24}36.7
& \cellcolor{green!17}49.5
& \cellcolor{green!24}63.3
& \cellcolor{green!17}50.5
& \cellcolor{green!23}16.2 \\
& GPT-5.2
&
&
& \cellcolor{green!54}53.9
& \cellcolor{green!56}73.9
& \cellcolor{green!55}55.6
& \cellcolor{green!57}76.0
& \cellcolor{green!55}44.4
& \cellcolor{green!57}24.0
& \cellcolor{yellow!20}0.0 \\
& GPT-5.2 + Exp
& $\checkmark$
&
& \cellcolor{green!60}\bfseries57.9
& \cellcolor{green!60}\bfseries76.7
& \cellcolor{green!60}\bfseries58.9
& \cellcolor{green!60}\bfseries78.1
& \cellcolor{green!60}\bfseries41.1
& \cellcolor{green!60}\bfseries21.9
& \cellcolor{green!17}\bfseries7.4 \\

\bottomrule
\end{tabular}

\caption{\textbf{Performance comparison on RareArena rare diseases subset benchmark (\%)}. All values are rounded to three significant figures. Relative improvement is computed based on Top-1 Total over the baseline (31.1\%), except for frontier LLM comparisons where GPT-4o and GPT-5.2 are each compared against their own base model. Values better than the base are \textcolor{green}{greener}, values worse than the base are \textcolor{red}{redder}.}
\label{tab:main_results}
\end{table*}

\section{Experiments}
In this section, we conduct experiments and analyses to show the effectiveness of the \textsc{MedDoX}. Our experiments are designed to answer the following core research questions (RQs):
\begin{itemize}[leftmargin=*, itemsep=0pt, topsep=0pt, parsep=0pt, partopsep=0pt]
    \item \textcolor{teal}{\textsf{\textbf{RQ1}}} Domain Advancement:
    Can the framework effectively improve the clinical reasoning and diagnostic capabilities of LLMs in long-tail, high-risk medical scenarios, such as rare diseases?

    \item \textcolor{teal}{\textsf{\textbf{RQ2}}} Generalization:
    Can a structured experience repository guide reasoning more effectively than chunk-based RAG and document-level SFT in different models?

    \item \textcolor{teal}{\textsf{\textbf{RQ3}}} Multi-Agent Necessity:
    Are the performance gains driven by multi-agent experience synthesis rather than simpler document augmentation strategies?
    
    \item \textcolor{teal}{\textsf{\textbf{RQ4}}} Mechanism Validation: 
    What are the respective contributions of experience scale, experience type, and the hybrid retrieval mechanism to the final performance?

    \item \textcolor{teal}{\textsf{\textbf{RQ5}}} Evidence-Grounded Reasoning:
    Under a setting where the model is \textit{instructed to rely entirely} on external evidence, can our framework better support reasoning in high-risk domains?
\end{itemize}

\noindent\textbf{Benchmarks.} We constructed our benchmark based on the subset of RareArena \cite{chen2026rarearena}, CMExam \cite{liu2023benchmarking}, and MedQA \cite{jin2021disease}. No RareArena test questions or case descriptions were used during experience synthesis or hyperparameter selection.

\noindent\textbf{Baselines.} 
In the evaluation stage, we selected the open-source model Qwen3.5-9B as the base model (unless otherwise stated) to demonstrate that small language models (SLMs) can achieve substantial capability gains when equipped with the experience repository. 
We compare our model with the following three categories of baselines:

\textbf{(1)} SFT-based methods, including medical fine-tuned SLMs (HuatuoGPT-o1-7B \cite{chen2024huatuogpt}, MedReason-8B \cite{wu2025medreason}, Meerkat-7B \cite{kim2025small}, FineMedLM-o1 (8B) \cite{yu2025finemedlm}, ClinicalGPT-R1 \cite{lan2025clinicalgpt}) and document-specific fine-tuned base models;

\textbf{(2)} RAG-based methods, covering \textit{i)} standard document-level RAG, \textit{ii)} enhanced retrieval strategies such as MedCPT \cite{jin2023medcpt} and SELF-RAG \cite{asai2024self}, and \textit{iii)} Agentic RAG approaches that incorporate dynamic query generation and interleaved retrieval–reasoning, including Search-R1 \cite{jin2025search} and Search-o1 \cite{li2025search}.

\textbf{(3)} Closed-source LLMs, we test on GPT-4o \cite{hurst2024gpt} and GPT-5.2 \cite{openai2025gpt52} to show scalability.

\begin{figure}[t]
    \centering
    \includegraphics[width=1\linewidth]{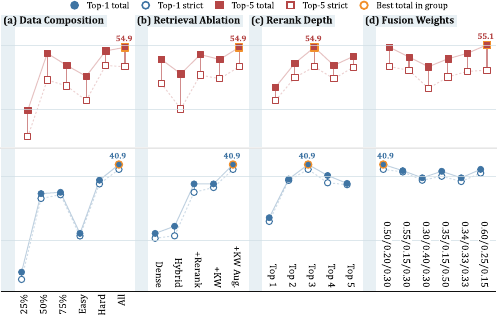}
    \caption{\textbf{Ablation summary.} Each row reports accuracy in one horizontal glyph, open markers denote strict accuracy, filled markers denote total accuracy, and the short segment shows the strict-to-total gap. }
    \label{fig:ablation}
\end{figure}

\subsection{Main Results}

Table \ref{tab:main_results} reports the overall results of different methods on the rare disease diagnosis subset. As shown, \textsc{MedDoX} achieves the best performance across all core metrics. Using Qwen3.5-9B as the base model, after integrating the \textsc{MedDoX} experience repository, the Top-1 Strict improves from .301 to .406 and Top-5 Strict improves from .465 to .534, corresponding to absolute gains of 10.43 and 6.82 \textit{pp.}, respectively  (\textbf{\textcolor{teal}{\textsf{RQ1}}}). 

\textsc{MedDoX} demonstrates a clear advantage over standard document-level RAG methods in rare disease diagnosis. Notably, even advanced approaches such as SELF-RAG with rerankers underperform a zero-shot baseline. This suggests that the key bottleneck is not retrieving facts, but organizing them into clinically coherent reasoning paths.

In rare disease settings, patients often present with common symptoms that map to numerous prevalent conditions. Direct RAG therefore retrieves semantically similar yet clinically irrelevant documents, introducing substantial noise. Because rare diseases are defined by specific constellations of findings rather than isolated symptoms, standard semantic matching struggles to align a composite presentation with dispersed knowledge fragments.

Document-level fine-tuning also fails to produce stable improvements. This suggests that parameter updates based on limited documents and synthetic train data may lead the model to overfit superficial local patterns, thereby compromising its original diagnostic capabilities. Medically fine-tuned small models exhibit weak performance on this task.

Moreover, on GPT-4o, integrating the experience repository improves Top-1 Strict from 31.6\% to 36.7\%. The stronger GPT-5.2 already achieves high performance on its own, our framework still boosts its Top-1 Strict from 53.9\% to 57.9\%. 
The improvements transfer to closed-source models. For GPT-4o, \textsc{MedDoX} increases Top-1 Strict from 31.6\% to 36.7\%, a gain of 5.12 percentage points. For GPT-5.2, it increases the same metric from 53.9\% to 57.9\%, a gain of 3.98 percentage points. These consistent gains indicate that the repository is not tied to a particular model architecture.

These results show that the benefits of \textsc{MedDoX} are not limited to open models (\textbf{\textcolor{teal}{\textsf{RQ2}}}). Even for commercial large language models with strong medical reasoning capabilities, structured experiences still provide additional gains. We hypothesize that this is because the experience repository does not simply supplement isolated facts; rather, it provides a document-specific diagnostic paradigm: which symptoms should be treated as key clues, which examination findings support particular rare diseases, how differential diagnoses should be organized, and how documentary evidence should be translated into a final diagnosis. As the underlying model becomes stronger, the absolute gains brought by the experience repository become smaller, but the improvements remain consistent. This indicates \textsc{MedDoX} may benefit models by enabling reasoning-pattern transfer for smaller models while calibrating long-tail knowledge in stronger models.

\renewcommand{\arraystretch}{0.75}

\begin{table*}[t]
\centering
\scriptsize
\caption{\textbf{Performance Comparison on MedQA and CMExam Benchmark}}
\label{tab:textbook}
\begin{tabular}{llcccc}
\toprule
\textbf{Dataset} & \textbf{Method} & \textbf{Overall Acc} & \textbf{Answered Acc} & \textbf{Abstention Rate} & \textbf{Ans Acc $\Delta$} \\
\midrule

\multirow{2}{*}{MedQA} 
& Textbook BM25 Top-6 
& 79.68\% (2730/3426) 
& 90.76\% 
& 12.20\% 
& -- \\

& \cellcolor{yellow!20} Experience Hybrid Rerank 
& \cellcolor{yellow!20} 80.01\% (2741/3426) 
& \cellcolor{yellow!20} 91.25\% 
& \cellcolor{yellow!20} 12.30\% 
& \cellcolor{yellow!20} +0.54\% (relatively) \\

\midrule

\multirow{5}{*}{CMExam} 

& \cellcolor{gray!15} MedAlpaca - CMExam \cite{han2023medalpaca}
& \cellcolor{gray!15} 30.5\% 
& \cellcolor{gray!15} -- (F1: 30.4) 
& \cellcolor{gray!15} -- 
& \cellcolor{gray!15} Fine-tuned \\

& \cellcolor{gray!15} Huatuo - CMExam \cite{zhang2023huatuogpt}
& \cellcolor{gray!15} 28.6\% 
& \cellcolor{gray!15} -- (F1: 29.3) 
& \cellcolor{gray!15} -- 
& \cellcolor{gray!15} Fine-tuned \\

& \cellcolor{gray!15} LLaMA - CMExam \cite{touvron2023llama}
& \cellcolor{gray!15} 18.3\% 
& \cellcolor{gray!15} -- (F1: 20.6) 
& \cellcolor{gray!15} -- 
& \cellcolor{gray!15} Fine-tuned \\

& Textbook RAG 
& 44.33\% 
& 84.26\% 
& 47.39\% 
& -- \\

& \cellcolor{yellow!20} Experience Hybrid Rerank 
& \cellcolor{yellow!20} 48.93\% 
& \cellcolor{yellow!20} 87.50\% 
& \cellcolor{yellow!20} 44.08\% 
& \cellcolor{yellow!20} +3.84\% (relatively) \\

\bottomrule
\end{tabular}
\end{table*}

\begin{figure*}[htbp]
    \centering
    \includegraphics[width=1\linewidth]{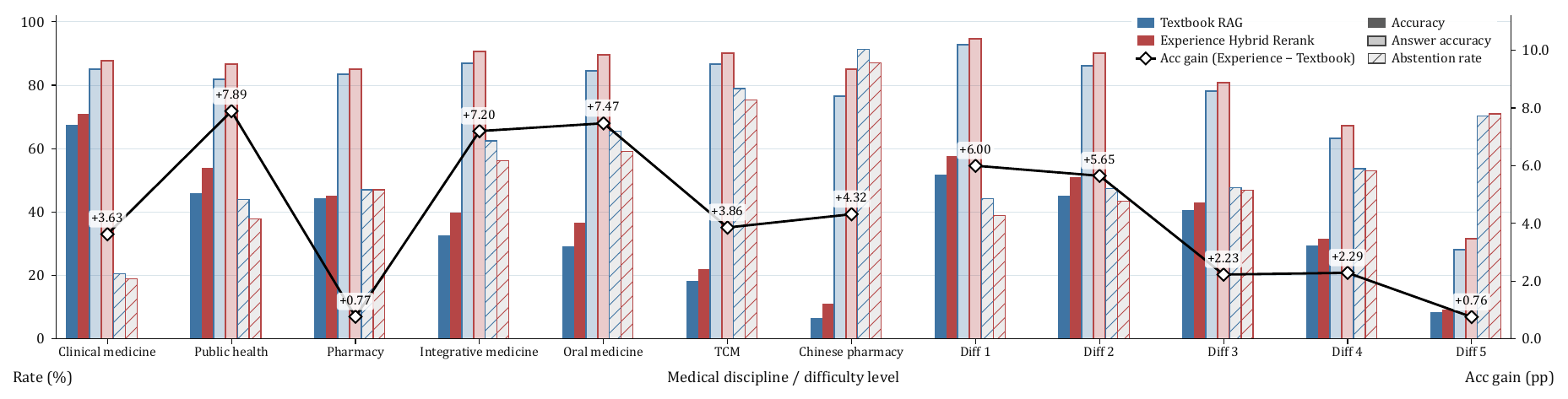}
    \caption{\textbf{Comparison of Textbook RAG and Experience.} Medical disciplines appear on the left and difficulty levels (Diff 1-5 = easiest-hardest) on the right. A black line on the right axis shows the accuracy gain.}
    \label{fig:textbook}
\end{figure*}

\subsection{Component Analysis}
We conduct a component analysis to verify whether the gains of \textsc{MedDoX} arise from multi-agent experience synthesis rather than simpler augmentation strategies. 
All methods use the same document chunks, matched generation budgets, and the same inference-time retrieval pipeline.

Table~\ref{tab:component} shows three main findings. 
First, in the \textit{Experience Information} group, Single LLM underperforms the baseline, and adding a judge yields only a modest recovery. 
Meerkat-style QA generation improves over these variants, but remains far behind full \textsc{MedDoX}. 
This suggests that the gains are not explained by merely converting documents into structured QA pairs or experience-like entries; instead, they depend on the collaborative synthesis process. 
Second, in the \textit{Information-Density Controls} group, both summary-augmented and QA-augmented RAG perform worse than the baseline. 
This indicates that our framework does not benefit simply from denser retrieved contexts. 
Since retrieved medical contexts may already contain noise or irrelevant evidence, naively augmenting them can amplify unhelpful information rather than provide reliable guidance. 
Third, the \textit{Component Variants} show that removing either the judge or the reflector hurts performance, indicating that quality control and reflective summarization are both necessary.
Overall, these results indicate that \textsc{MedDoX}'s improvement comes from structured, evidence-grounded, and reusable experience enabled by multi-agent collaboration (\textbf{\textcolor{teal}{\textsf{RQ3}}}).





\definecolor{bestgray}{gray}{0.88}
\definecolor{bestyellow}{RGB}{255, 242, 204}

\begin{table}[t]

\centering
\scriptsize
\begin{tabular}{l l c c}
\toprule
\textbf{Category} & \textbf{Method} & \textbf{Top-1 Str} & \textbf{Top-5 Str} \\
\midrule
\textemdash & Baseline & 30.1 & 46.5 \\
\midrule
\multirow{3}{*}{\shortstack[l]{Experience\\Information}}
 & Single LLM & 28.8 & 45.1 \\
 & Single LLM w/ Judge & 29.3 & 46.5 \\
 & Meerkat QA Generation & \cellcolor{bestgray}32.6 & \cellcolor{bestgray}48.5 \\
\midrule
\multirow{2}{*}{\shortstack[l]{Information-Density\\Controls}}
 & Summary-augmented RAG & \cellcolor{bestgray}26.8 & \cellcolor{bestgray}43.3 \\
 & QA-augmented RAG & 25.6 & 41.9 \\
\midrule
\multirow{2}{*}{\shortstack[l]{Component\\Variants}}
 & MedDoX w/o Judge & 38.6 & 52.2 \\
 & MedDoX w/o Reflector & \cellcolor{bestgray}39.1 & \cellcolor{bestgray}52.6 \\
\midrule
Ours & Full MedDoX & \cellcolor{bestyellow}\textbf{40.6} & \cellcolor{bestyellow}\textbf{53.4} \\
\bottomrule
\end{tabular}
\caption{
\textbf{Controlled analysis of experience synthesis on RareArena.}
All methods use identical document chunks, the same number of generated experiences or augmented entries, and the same pipeline at inference time. \textit{Str: Strict}.
}
\label{tab:component}
\end{table}

\subsection{Ablation and Parameter Study}
Our ablation results (Figure \ref{fig:ablation}) show that the proposed experience memory consistently improves rare disease diagnosis, and that both memory content and retrieval design are important  (\textbf{\textcolor{teal}{\textsf{RQ4}}}). Increasing the memory scale steadily improves performance over the no-memory baseline, although the gain becomes smaller after moderate coverage, suggesting diminishing returns. In addition, \textit{Hard} experiences contribute more than \textit{Easy} ones, while combining both yields the best overall results, indicating that conceptual medical knowledge and case-level diagnostic reasoning are complementary. On the retrieval side, replacing raw document chunks with structured experiences already brings clear gains, and adding keyword expansion and reranking further improves performance by better aligning retrieved experiences with the current case. We also find that retrieving a small number of experiences works best, with Top-3 giving the strongest trade-off between effectiveness and noise. For the fusion weights, the default setting \(w=(0.5, 0.2, 0.3)\) yields the best Top-1 accuracy, and the other tested settings change the results only slightly.

\subsection{Evidence-grounded Reasoning}
Beyond the rare-disease diagnosis setting, we further evaluate \textsc{MedDoX} on general medical examination benchmarks. Unlike the rare-disease experiments, the goal here is not to test the model's parametric medical knowledge, but to assess whether, under strict evidence constraints, a structured experience repository can better support medical exam reasoning than conventional retrieval over document chunks (\textbf{\textcolor{teal}{\textsf{RQ5}}}).

To this end, we adopt an \textit{evidence-grounded evaluation} setting: The model is explicitly instructed to answer only when the retrieved evidence supports the answer and to abstain otherwise. When the retrieved evidence is insufficient for an answer, the model should abstain. This setting is closer to real-world medical deployment scenarios that require traceability, and it also distinguishes between a model that \textit{knows} the answer and one that can \emph{derive} the answer from evidence. 
In this experiment, we use eight authoritative medical textbooks as the external knowledge source and compare two retrieval paradigms: RAG and Experience. This prompting-based setup cannot fully prevent the model from drawing on parametric knowledge.

Overall, the results in Table \ref{tab:textbook} and Figure \ref{fig:textbook} show that under strict evidence constraints, \textsc{MedDoX} consistently outperforms Textbook RAG. Results of fine-tuned models (gray) are not directly comparable. Compared with original textbook passages, experience entries make it easier for the model to identify actionable support from external information. The improvement is particularly evident on CMExam, where knowledge coverage is more uneven and question types are more challenging, while on MedQA the gain is smaller because the textbook-retrieval baseline is already strong.

\section{Conclusion}

In this paper, we presented \textsc{MedDoX}, a multi-agent experience learning framework that reframes document-grounded clinical reasoning from static passage retrieval to structured experience synthesis. By organizing medical texts into an explorable document forest, \textsc{MedDoX} distills domain knowledge into reusable, evidence-grounded reasoning exemplars. Experiments on RareArena, CMExam, and MedQA show consistent gains across small and frontier models, especially in long-tail rare-disease diagnosis. Future work will handle evolving clinical guidelines and multimodal patient records.

\section*{Acknowledgements}

This work was supported by the National Natural Science Foundation of China (No. 62306132), the Guangdong Basic and Applied Basic Research Foundation (No. 2025A1515011564). We thank the anonymous reviewers for their insightful feedback on this work.

\bibliography{aaai2027}

\end{document}